\documentclass[10pt,twocolumn,letterpaper]{article}

\ifdefined\pdfsuppressptexinfo
\fi
\ifdefined\pdfinfoomitdate
\fi
\ifdefined\pdftrailerid
  \pdftrailerid{}
\fi
\usepackage[pagenumbers]{cvpr}
\usepackage{placeins}
\usepackage{needspace}
\usepackage{microtype}

\definecolor{cvprblue}{rgb}{0.21,0.49,0.74}
\usepackage[breaklinks,colorlinks,allcolors=cvprblue]{hyperref}

\title{E3G: Efficient 3D Scene Generation via\\Consistent Equal-Area Panoramic Synthesis}

\hypersetup{
  pdfcreator={},pdfproducer={},
  pdftitle={E3G: Efficient 3D Scene Generation via Consistent Equal-Area Panoramic Synthesis},
  pdfauthor={Zhaopei Han, Xiaoyu Zhang, Xiaojun Xiang, Shuolin Xu, Feng Zhou, Jingjiao You, Guofeng Zhang, Haomin Liu}
}
\newcommand{\eauthor}[3]{%
  \href{https://openreview.net/profile?id=\string~#1}{\textcolor{black}{#2}}\textsuperscript{#3}}
\author{%
  \eauthor{ZhaopeiHan1}{Zhaopei Han}{1,2\,\textasteriskcentered\,\textdagger}\qquad
  \eauthor{Xiaoyu_Zhang24}{Xiaoyu Zhang}{2\,\textasteriskcentered}\qquad
  \eauthor{Xiaojun_Xiang1}{Xiaojun Xiang}{2}\qquad
  \eauthor{Shuolin_Xu1}{Shuolin Xu}{2\,\textdagger}\\[2pt]
  \eauthor{Feng_Zhou11}{Feng Zhou}{1,2\,\textdagger}\qquad
  \eauthor{Jingjiao_You1}{Jingjiao You}{2\,\textdagger}\qquad
  \eauthor{Guofeng_Zhang3}{Guofeng Zhang}{2,3\,\textdaggerdbl}\qquad
  \eauthor{Haomin_Liu1}{Haomin Liu}{2}\\[5pt]
  \normalsize \textsuperscript{1}Beijing University of Posts and Telecommunications\qquad
  \textsuperscript{2}InSpatio Research\\
  \normalsize \textsuperscript{3}State Key Lab of CAD\&CG, Zhejiang University
}

\makeatletter
\g@addto@macro\@thanks{%
  \footnotetext[1]{Equal contribution.}%
  \footnotetext[2]{Work done during internships at InSpatio Research.}%
  \footnotetext[3]{Corresponding author.}}
\patchcmd{\@maketitle}{\vskip .375in}{\vskip 3pt}{}{}
\patchcmd{\@maketitle}{\vspace*{24pt}}{\vspace*{10pt}}{}{}
\patchcmd{\@maketitle}{\vspace*{12pt}}{\vspace*{1pt}}{}{}
\apptocmd{\@maketitle}{% !TeX root = ../main.tex
\begin{minipage}{\textwidth}
    \centering
    \includegraphics[width=\linewidth]{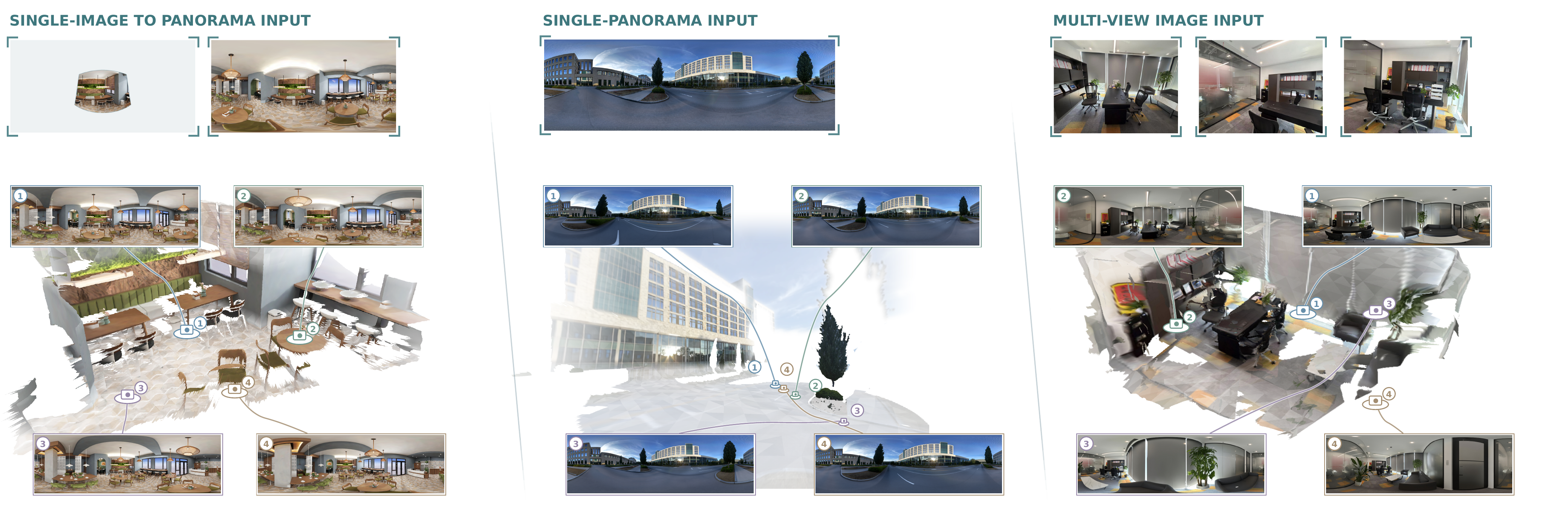}
    \captionof{figure}{\textbf{E3G overview.} Image or panoramic observations provide a coarse 3D cache that guides joint generation of panoramas at requested viewpoints. Colored frames show E3G-generated panoramas in the middle and right examples and reference observations in the left-hand example. E3G combines visual fidelity, cross-view consistency, and pose adherence, while few-step distillation further reduces generation time.}
    \label{fig:teaser}
\end{minipage}
\par\vspace{10pt}
}{}{\PackageError{E3G}{Unable to insert teaser}{}}
\makeatother

\begin{document}
\microtypesetup{activate=false}
\maketitle
\raggedbottom
% !TeX root = ../main.tex
\begin{abstract}
Realistic 3D environments with coherent spatial structure are central to immersive simulation and interactive exploration.
Recent generative approaches leverage panoramic synthesis to provide broader scene coverage than perspective images, reducing ambiguities caused by limited fields of view.
However, generating dense panoramic videos is computationally expensive, and cross-view consistency remains challenging.
We present E3G, a framework for efficient, spatially consistent 3D scene generation.
Given a partially observed scene and target camera poses, E3G directly synthesizes sparse panoramas at the requested viewpoints.
Our key design is to jointly denoise these panoramas on a cylindrical equal-area (CEA) grid, coordinating completion across views while avoiding intermediate frames and reducing polar oversampling, thereby improving generation efficiency.
Target-aligned geometric renderings guide this process, with CEA-RoPE encoding spherical relationships to preserve panoramic continuity and local structure.
We further apply few-step distillation to substantially accelerate generation while retaining cross-view consistency.
Experiments on indoor and outdoor scenes show higher visual fidelity and cross-view geometric consistency with substantially faster generation than the compared video baselines.
Code and dataset will be released.
\end{abstract}
  
% !TeX root = ../main.tex
\section{Introduction}

\label{sec:intro}

Generating complete, realistic, and spatially consistent 3D environments is essential for high-fidelity world simulation, with broad applications in embodied intelligence~\cite{zhong2025unrealzoo}, robotic training and evaluation~\cite{airsim2017fsr}, virtual reality, and interactive content creation. Recent advances in generative models have demonstrated remarkable capabilities in high-fidelity visual synthesis and geometrically plausible content generation~\cite{gao2024cat3d,ren2025gen3c}, offering a promising pathway toward complete 3D scene generation.

However, generating complete 3D environments while simultaneously ensuring global spatial consistency and local visual fidelity remains a significant challenge. Perspective video generation~\cite{yu2024viewcrafter,ren2025gen3c}, as a prevailing paradigm, is inherently constrained by its limited field of view (FoV), making it difficult to maintain consistent observations over long camera trajectories due to incomplete coverage of the 3D environment~\cite{chen2026pantheon360}. Covering the surrounding environment requires revealing unseen regions along complex camera trajectories, creating further challenges for consistency.

Recently, panoramic video generation has emerged as a promising alternative~\cite{lu2024genex,yang2025matrix3d,liu2026omniroam,li2026panoworld_insta360}. By maintaining observations across all viewing directions, panoramic video provides a more comprehensive representation of the surrounding environment, substantially simplifying the camera trajectories required for complete 3D scene generation. Moreover, its holistic scene context facilitates spatial consistency that is difficult to achieve with perspective video generation~\cite{chen2026pantheon360}. However, generating panoramic videos introduces substantial computational overhead. In the widely adopted equirectangular projection (ERP), a 1K panoramic image provides an effective pixel resolution in the forward viewing direction comparable to that of a 256-resolution perspective image. Such limited effective resolution not only leads to blurry scene details but, as demonstrated in our experiments, also undermines the spatial consistency of generated content.

To achieve both efficiency and high visual fidelity, we propose E3G, an efficient 3D world generation framework based on multi-view consistent panoramic synthesis.

First, rather than relying on dense video frame prediction, we introduce a sparse multi-view panoramic joint denoising framework that enables the generation of high-resolution, spatially consistent panoramic observations. By avoiding dense temporal sampling and applying few-step distillation, our framework supports 2K panoramic generation within only 1--2 minutes, offering a substantial efficiency advantage over the compared video-based approaches.

Second, we replace the widely adopted equirectangular projection (ERP) with cylindrical equal-area (CEA) projection and introduce CEA-RoPE, a projection-aware rotary positional encoding that incorporates spherical relationships into Diffusion Transformers (DiTs) to preserve panoramic continuity and local structure. Unlike ERP, which allocates nearly half of its pixels to disproportionately represent small regions near the poles, CEA provides a more balanced pixel distribution across the spherical domain. As illustrated in Fig.~\ref{fig:cea_erp}, CEA increases the number of pixels allocated to the forward-facing scene by nearly 50\% under the same total pixel budget, substantially improving effective pixel utilization and enabling sharper, more spatially consistent generation. This more balanced pixel allocation also eliminates the need for loss resampling during panoramic training.

Furthermore, following the use of a 3D cache for view generation~\cite{ren2025gen3c} and mesh-rendering guidance for panoramic synthesis~\cite{yang2025matrix3d}, we incorporate a scene-level coarse mesh to provide explicit geometric guidance during generation. By providing geometric references at target viewpoints, this 3D cache guides panoramic synthesis along the requested camera trajectories, thereby improving trajectory accuracy and geometric consistency.

We evaluate E3G on trajectories from Replica~\cite{replica19arxiv}, UnrealZoo~\cite{zhong2025unrealzoo}, and AirSim~\cite{airsim2017fsr}, covering both indoor and outdoor environments. Extensive experiments demonstrate that E3G consistently outperforms existing approaches in terms of spatial consistency and reconstruction fidelity while achieving substantially higher computational efficiency. Although trained only on indoor data, E3G maintains cross-view consistency beyond the training domain.

Our main contributions are summarized as follows:
\begin{itemize}
    \item We propose E3G, an efficient 3D world generation framework based on sparse multi-view panoramic joint denoising, enabling high-resolution and spatially consistent scene generation with substantially reduced computational cost.
    \item We introduce CEA projection and a tailored CEA-RoPE for panoramic generation, improving effective pixel utilization and thereby enhancing both visual fidelity and spatial consistency.
    \item We conduct extensive experiments on indoor and outdoor benchmarks, demonstrating the effectiveness and advantages of E3G in generation quality, computational efficiency, and generalization to unseen scenes.
\end{itemize}

\microtypesetup{activate=true}
% !TeX root = ../main.tex
\vspace{-2mm}
\section{Related Work}
\label{sec:related}

\noindent\textbf{3D Scene Generation.}
Scene generation with image and video priors combines content synthesis with explicit 3D reconstruction. Text2Room~\cite{hollein2023text2room} iteratively inpaints novel views and fuses their estimated depth into a textured mesh, while LucidDreamer~\cite{chung2023luciddreamer} aligns generated point clouds before optimizing 3D Gaussians. CAT3D~\cite{gao2024cat3d} jointly synthesizes views for radiance-field reconstruction, and ViewCrafter~\cite{yu2024viewcrafter} uses geometry-conditioned video generation to supervise 3D Gaussian optimization. Matrix-3D~\cite{yang2025matrix3d} extends this pipeline to panoramic videos with feed-forward and optimization-based reconstruction. These methods maintain consistency through alignment with an evolving scene representation or coordinated view synthesis before reconstruction.

\medskip
\noindent\textbf{Perspective-based Multi-view Consistent Generation.}
Generative novel view synthesis completes content absent from input observations. Zero-1-to-3~\cite{liu2023zero123} targets objects, while ZeroNVS~\cite{sargent2023zeronvs} extends synthesis to scenes. CAT3D~\cite{gao2024cat3d} and MultiDiff~\cite{muller2024multidiff} jointly denoise multiple views with cross-view attention. MotionCtrl~\cite{wang2023motionctrl} and CameraCtrl~\cite{he2024cameractrl} condition video diffusion on camera trajectories, while CamCo~\cite{xu2024camco} uses epipolar attention to relate source and target features. ViewCrafter~\cite{yu2024viewcrafter} and GEN3C~\cite{ren2025gen3c} use rendered geometry to anchor observed structure at target poses. Newly revealed regions require consistent completion; with limited fields of view, scene-wide generation must coordinate this completion across both camera positions and viewing directions.

\medskip
\noindent\textbf{Panorama-based Multi-view Consistent Generation.}
Panoramic generation provides full-sphere context at each viewpoint. Text2Light~\cite{chen2022text2light} and PanoDiff~\cite{wang2023panodiff} synthesize or complete panoramas, while HORIZON~\cite{horizon} models spherical distortion and wrap-around continuity. MVDiffusion~\cite{tang2023mvdiffusion} links overlapping perspective views through correspondence-aware attention, and CubeDiff~\cite{kalischek2025cubediff} jointly denoises cubemap faces. Beyond a single camera center, Stepper~\cite{wimbauer2026stepper} expands scenes at fixed step lengths, constraining viewpoint spacing. Jia et al.'s PanoWorld~\cite{jia2026panoworldgenerativespatialworld} generates whole-house panoramas with a floorplan-derived shell and 3D Gaussian memory, assuming that the global layout is supplied in advance.

Panoramic video methods extend generation along trajectories. GenEx~\cite{lu2024genex} supports video-based exploration; Matrix-3D~\cite{yang2025matrix3d} and Pantheon360~\cite{chen2026pantheon360} use rendered geometry, OmniRoam~\cite{liu2026omniroam} combines preview and refinement, and Li et al.'s PanoWorld~\cite{li2026panoworld_insta360} combines panoramic ray conditioning with geometric memory. To handle spherical image structure, 360DVD~\cite{wang2024dvd360} uses latent rotation and circular padding for wrap-around continuity; PanoWan~\cite{xia2025panowan} additionally remaps the initial noise by latitude. PanoWorld-X~\cite{yin2025panoworldx} introduces spherical attention, while Jiang et al.'s PanoWorld~\cite{panoworld2026} uses latitude-aware rotary encoding. These adaptations operate on ERP grids, retaining denser sampling near the poles. The video formulation also generates intermediate trajectory frames.

\medskip
E3G jointly generates full-sphere observations at specified viewpoints from partial inputs, using source-mesh renderings to anchor structure and joint attention to coordinate completion. Direct target-view generation avoids intermediate video frames, while CEA sampling and spherical positional encoding address spatial sample allocation and relationships on the sphere.

% !TeX root = ../main.tex
\vspace{-2mm}
\section{Method}
\label{sec:method}

\par\smallskip\noindent
\begin{minipage}{\columnwidth}
  \centering
  \includegraphics[width=\linewidth]{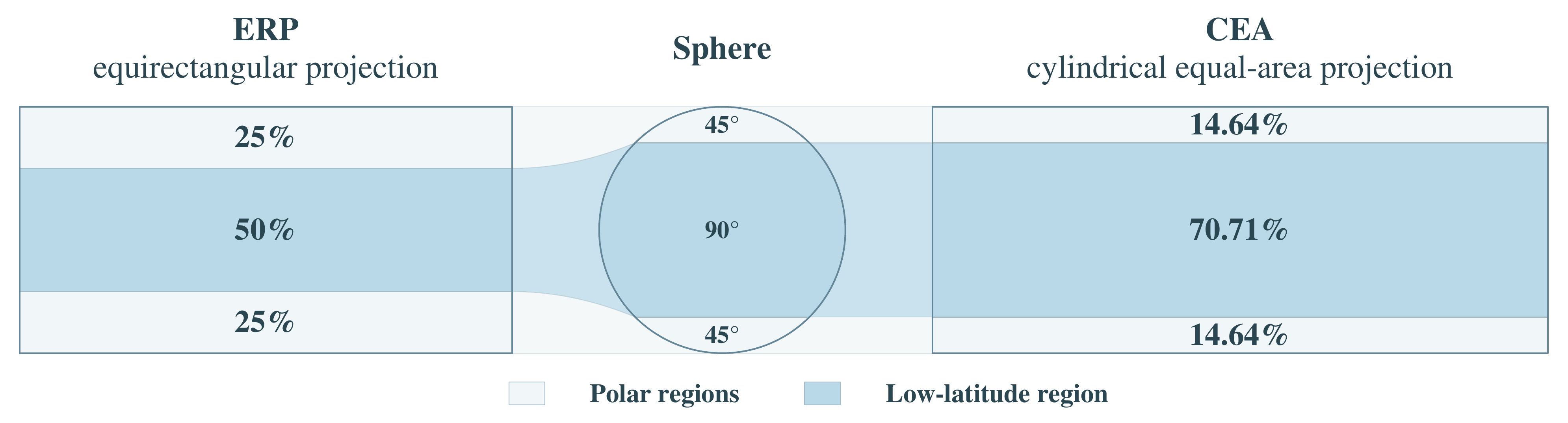}
  \captionof{figure}{Sampling allocation in ERP and CEA. CEA allocates a larger fraction of samples to low latitudes and fewer to polar regions.}
  \label{fig:cea_erp}
\end{minipage}
\par\smallskip

\begin{figure*}[t]
    \centering
    \includegraphics[width=\textwidth]{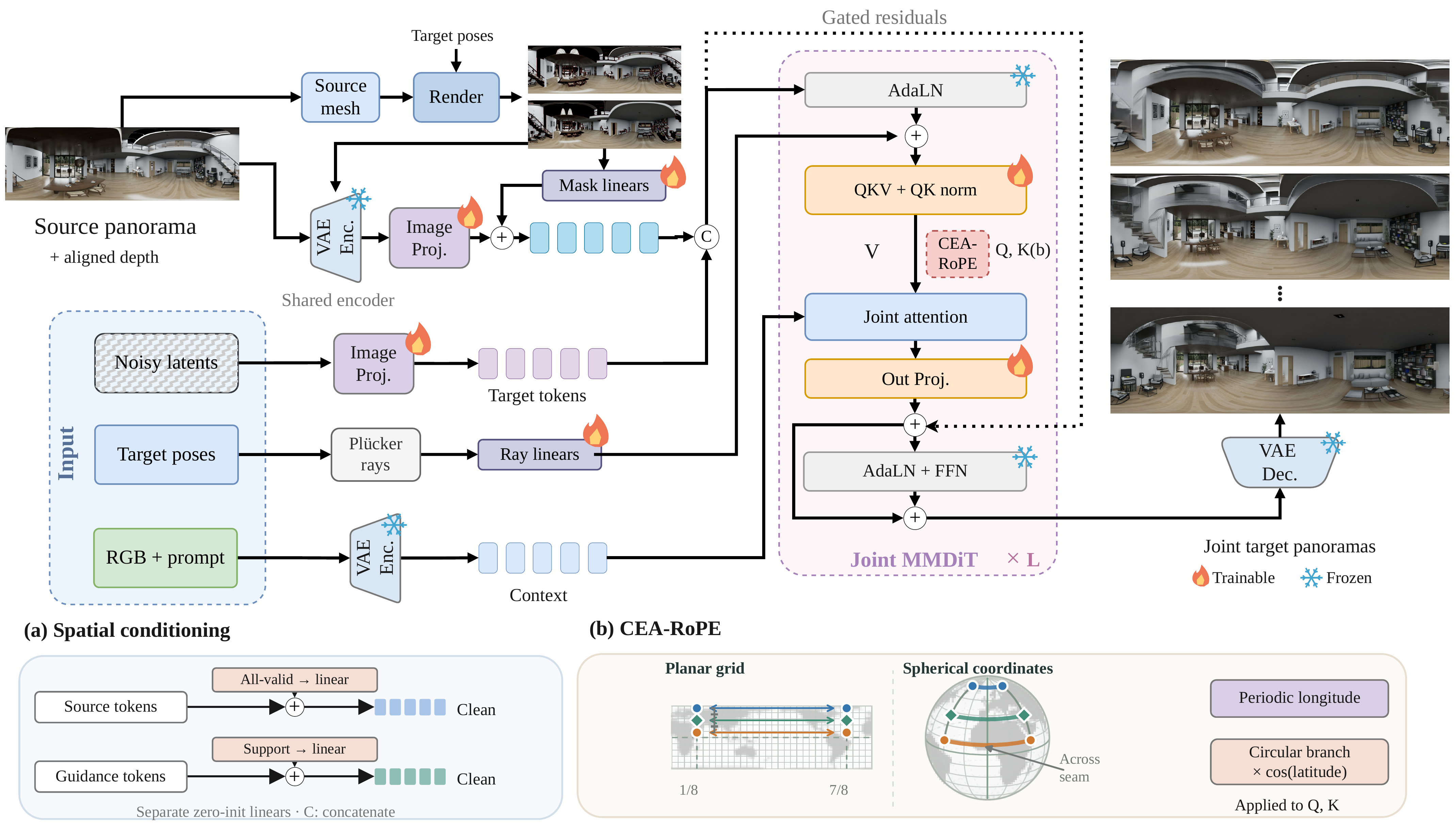}
    \caption{Overview of E3G. A mesh reconstructed from source RGB-D provides rendered guidance at the requested viewpoints. Source appearance, rendering masks, and projected camera rays condition joint generation of the target panoramas. Insets illustrate spatial conditioning and CEA-RoPE.}
    \label{fig:framework}
\end{figure*}

\subsection{Preliminaries}
\label{sec:problem}

\paragraph{Equal-area panoramas.}
Equirectangular projection (ERP) samples longitude and latitude uniformly, allocating increasingly dense samples per unit spherical area toward the poles.
E3G uses Lambert cylindrical equal-area (CEA) projection~\cite{projcea}, mapping longitude \(\lambda\in[-\pi,\pi)\) and latitude \(\phi\in[-\pi/2,\pi/2]\) to normalized image coordinates \((u,v)\):
\begin{equation}
u=\frac{\lambda+\pi}{2\pi},\qquad v=\frac{1-\sin\phi}{2}.
\label{eq:cea_coords}
\end{equation}
Equal-sized cells cover equal spherical areas, shifting sampling from the poles toward lower latitudes at a fixed raster size (Figure~\ref{fig:cea_erp}).
With the equator as its standard parallel, spherical Lambert CEA has a natural aspect ratio of \(\pi:1\).
For implementation convenience, we use a nearby ratio of 3.2:1, reducing the sample count relative to 2:1 ERP at the same width while retaining full-sphere coverage.

\paragraph{Task formulation.}
Given a coarse 3D scene representation and target camera poses, E3G jointly generates target panoramas with consistent completion of unseen regions.
Source observations provide appearance context, while the coarse geometry provides spatial guidance at the requested viewpoints.
Camera poses and scene geometry share a coordinate system and metric scale.
Image conditions and outputs use CEA during generation.

\subsection{Framework}
\label{sec:framework}

E3G adapts a pretrained multimodal diffusion Transformer (MMDiT) to learn a flow-matching velocity field for the joint distribution of panoramas at the requested viewpoints, conditioned on source appearance, rendered geometry, and semantic context (Figure~\ref{fig:framework}).
This field jointly transports target latents from Gaussian noise to coherent multi-view samples.

\paragraph{Spatial conditioning.}
A partial colored mesh reconstructed from source RGB-D provides target-aligned renderings and validity masks.
Unsupported pixels are marked invalid and filled with black.
The source panorama provides appearance features without reprojection.

A shared frozen VAE encodes source, rendered, and clean target panoramas; patchification and a shared image projection convert latents into tokens.
Token-aligned mask features pass through two separate zero-initialized linear layers, one for the all-valid source mask and one for rendering validity masks, before addition to the corresponding image tokens (Figure~\ref{fig:framework}a).

Camera geometry enters through Pl\"ucker rays~\cite{he2024cameractrl}.
At each CEA token center, \([\mathbf o\times\mathbf d;\mathbf d]\) concatenates ray moment and direction, with camera center \(\mathbf o\) and unit viewing direction \(\mathbf d\) in source coordinates.
Each block adds a zero-initialized linear ray projection to normalized, timestep-modulated image features before query/key/value projection.
A target and its rendering share the ray embedding; source tokens receive none.
A frozen vision-language encoder supplies semantic context from the source panorama and task prompt.

\paragraph{Joint generation.}
At each denoising step, noisy target tokens are concatenated with source and rendering tokens and processed jointly with semantic tokens through attention.
Each target's predicted velocity therefore depends on the entire evolving target set and shared conditions, capturing dependencies across viewpoints.

Let \(\mathbf z_0\) collect clean target latents into one vector and \(\mathcal C\) collect image, mask, ray, and semantic conditions.
At noise level \(t\in[0,1]\), the target state is \(\mathbf z_t=(1-t)\mathbf z_0+t\boldsymbol\epsilon\), with standard Gaussian noise \(\boldsymbol\epsilon\) of the same shape.
The backbone's flow-matching objective is
\begin{equation}
\mathcal L=
\mathbb E_{\mathbf z_0,\boldsymbol\epsilon,t}
\!\left[a(t)\left\|\mathbf v(\mathbf z_t,t;\mathcal C)
-(\boldsymbol\epsilon-\mathbf z_0)\right\|^2_{\mathrm{mean}}\right],
\label{eq:flow}
\end{equation}
where \(\mathbf v\) is the MMDiT-predicted conditional velocity field over joint target latents, \(a(t)\) the backbone's timestep weight, and the squared error averages over target latent elements.
Inference jointly denoises and decodes the targets.

\paragraph{Model adaptation.}
We train the image input projection, image-side attention query/key/value and output projections, query/key normalization, and mask and ray projections.
The VAE, vision-language encoder, context-side parameters, feed-forward layers, and timestep modulation remain frozen.

\subsection{CEA-Aware Rotary Positional Encoding}
\label{sec:cea_rope}

To align positional encoding with CEA sampling, we compute horizontal rotary phases from the spherical coordinates of CEA token centers (Figure~\ref{fig:framework}b).
An integer-cycle frequency band preserves longitude periodicity while approximating pretrained frequencies; the remaining channels encode circular coordinates scaled by the cosine of latitude to reflect the contraction of latitude circles toward the poles.
The backbone's vertical, view, and context encodings remain unchanged.

On an \(h\times w\) token grid, zero-indexed row \(r\) and column \(c\) correspond to \mbox{\(\phi_r=\arcsin(1-2(r+\tfrac12)/h)\)} and \mbox{\(\lambda_c=2\pi(c+\tfrac12)/w-\pi\)}.
For backbone horizontal rotary frequency \(\omega_k\) at zero-indexed frequency index \(k\), the phase is
\begin{equation}
\psi_k(r,c)=
\begin{cases}
\dfrac{2\pi n_k}{w}\bar c, & k<m,\\
\rho\omega_k\cos\phi_r\cos\lambda_c,
  & k\ge m,\ k\ \text{even},\\
\rho\omega_k\cos\phi_r\sin\lambda_c,
  & k\ge m,\ k\ \text{odd},
\end{cases}
\label{eq:phases}
\end{equation}
where \(\rho=w/(2\pi)\), \(\bar c=c-\lceil w/2\rceil\), and \(n_k=\operatorname{round}(\rho\omega_k)\).
Following SpheRoPE~\cite{spherope2026}, \(m\) counts consecutive frequencies from index zero whose scaled values are at least one and within 6\% of their nearest integers, relative to the scaled values.
Both branches are periodic across the seam.
These phases rotate query/key pairs for source, rendering, and target tokens; vertical phases remain linear in the centered CEA row index.
This parameter-free encoding of within-panorama positions complements pose-dependent rays.

\subsection{Training Data Construction}
\label{sec:training_data}

\paragraph{Data sources.}
We assemble 18,857 tracks spanning 1,232 scenes from OmniRooms, InteriorGS~\cite{miao2026towards,InteriorGS2025}, and a collection of high-quality 3D Gaussian scenes.
Each track supplies one source and five supervised targets with standardized camera conventions and depth units.
OmniRooms provides posed panoramic RGB-D observations; InteriorGS and the collected Gaussian scenes provide rendered tracks with alpha-blended depth.
We filter trajectories by bidirectional endpoint visibility: local mean depth toward the opposite endpoint must exceed camera separation at both endpoints.
This filters heavily occluded tracks and preserves shared scene content across views.

\paragraph{Reusing ERP data.}
Source, target, and rendered ERP panoramas are resampled onto the same CEA grid before encoding, using bilinear interpolation for RGB and nearest-neighbor interpolation for masks.
At equal image width, converting 2:1 ERP panoramas to our 3.2:1 CEA grid reduces vertical resolution while retaining full-sphere coverage.
Existing ERP panorama datasets can therefore be reused for CEA training through projection resampling, without collecting new observations.

% !TeX root = ../main.tex
\raggedbottom
\setlength{\textfloatsep}{10pt plus 2pt minus 2pt}
\setlength{\dbltextfloatsep}{6pt plus 2pt minus 2pt}
\setlength{\floatsep}{8pt plus 2pt minus 2pt}
\setlength{\dblfloatsep}{6pt plus 2pt minus 2pt}
\setlength{\intextsep}{8pt plus 2pt minus 2pt}
\captionsetup{skip=4pt}
\section{Experiments}
\label{sec:experiment}

\begin{figure*}[!t]
    \centering
    \includegraphics[width=\textwidth]{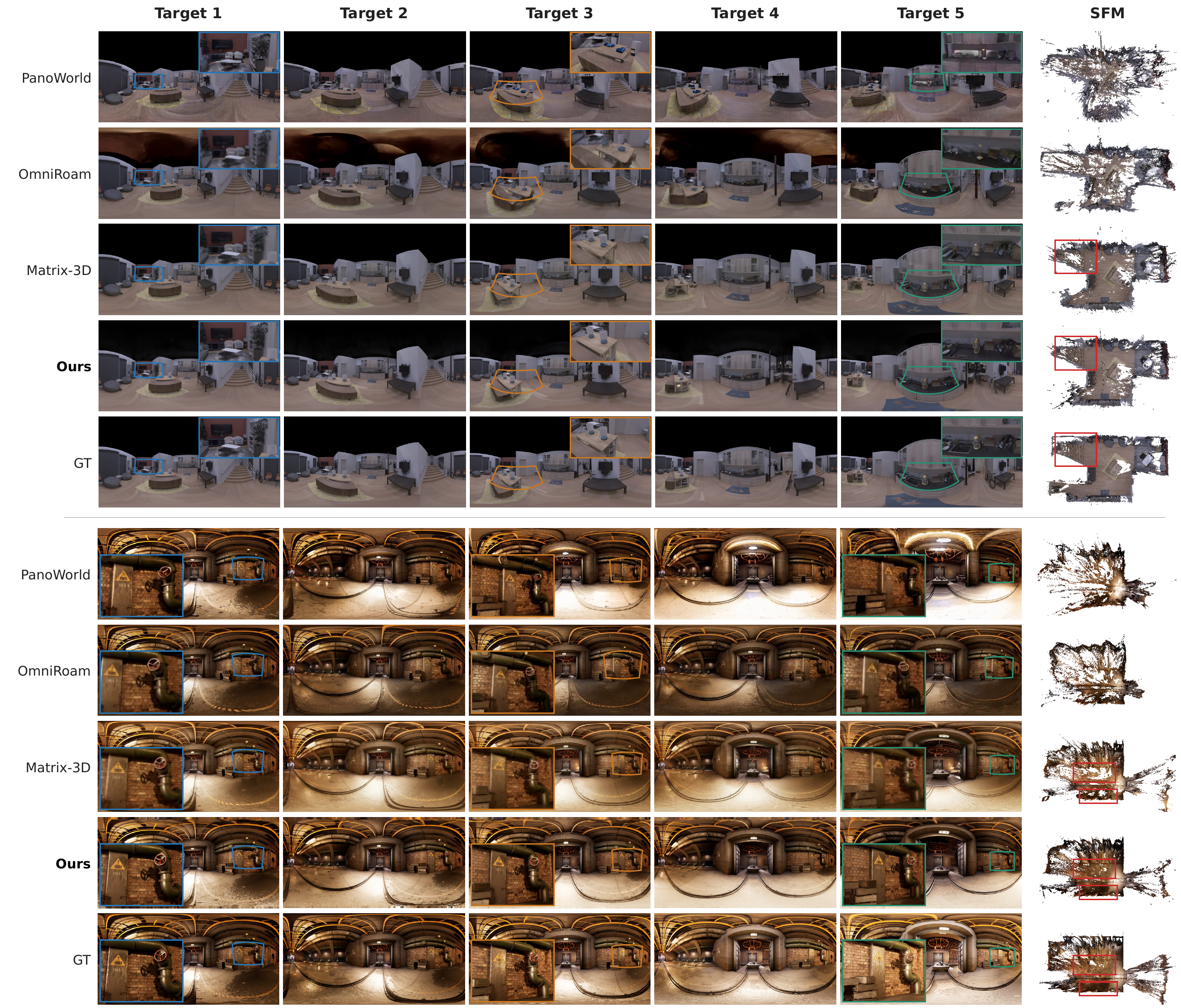}
    \caption{Qualitative comparison. Insets highlight corresponding scene details. The rightmost column shows top-down views of SfM reconstructions from the source and five target panoramas.}
    \label{fig:qualitative_comparison}
\end{figure*}

\subsection{Experimental Setup}
\label{subsec:expSetup}

\noindent\textbf{Implementation details.}
E3G builds on Qwen-Image-Edit-2511, using the data in Section~\ref{sec:training_data}.
Using 32 NVIDIA A800 GPUs, we train for 4,800 steps at \(1280\times400\) to learn cross-view-consistent generation, followed by 1,000 steps at \(2048\times640\) to adapt the model to high-resolution outputs.
Default E3G inference jointly generates five targets with 20 denoising steps and guidance scale~1.
Using DiffSynth-Studio's on-policy distillation (OPD)~\cite{li2026diffusionopd,zhou2026danceopd}, we train the five-step model for 50 updates with multi-step supervision from the original model along student sampling trajectories.

\par\smallskip\noindent\textbf{Baselines.}
We compare with panoramic methods PanoWorld~\cite{li2026panoworld_insta360}, Matrix-3D~\cite{yang2025matrix3d}, and OmniRoam~\cite{liu2026omniroam}, and perspective methods ViewCrafter~\cite{yu2024viewcrafter} and GEN3C~\cite{ren2025gen3c}.
Matrix-3D, ViewCrafter, and GEN3C use rendered geometric guidance; PanoWorld and OmniRoam use camera-motion conditioning.
Following Pantheon360~\cite{chen2026pantheon360}, each perspective method generates eight directional clips from the source panorama.
Source depth initializes geometry where supported and calibrates motion scale for PanoWorld and OmniRoam.
We use default inference pipelines and evaluate frames at the requested poses at a common resolution.

\par\smallskip\noindent\textbf{Evaluation datasets and metrics.}
The test set contains 160 indoor and outdoor RGB-D trajectories from Replica~\cite{replica19arxiv}, UnrealZoo~\cite{zhong2025unrealzoo}, and AirSim~\cite{airsim2017fsr}.
Each provides one source and five \(2048\times1024\) ERP targets with ground-truth poses.
All methods share source observations and requested poses; target images are used only for evaluation.
All panoramic methods are evaluated at an ERP resolution of \(1024\times512\).

\begin{table*}[!t]
    \centering
    \caption{Comparison with existing methods. Bold indicates the best value in each column.}
    \label{tab:main_comparison}
    \small
    \setlength{\tabcolsep}{2.5pt}
    \begin{tabular*}{\textwidth}{@{\extracolsep{\fill}}lcccccccc@{}}
        \toprule
        Method & PSNR\,\(\uparrow\) & SSIM\,\(\uparrow\) & LPIPS\,\(\downarrow\) & ATE (m)\,\(\downarrow\) & AUC@\(1^\circ\)\,\(\uparrow\) & Reproj. (\(^\circ\))\,\(\downarrow\) & MEt3R\,\(\downarrow\) & Time (min)\,\(\downarrow\) \\
        \midrule
        
        PanoWorld & 14.5651 & 0.5005 & 0.4296 & 0.6538 & 0.0492 & 0.2118 & 0.2671 & 7.60 \\
        OmniRoam & 15.8493 & 0.5604 & 0.4026 & 0.5888 & 0.0858 & 0.2408 & 0.2564 & 10.91 \\
        Matrix-3D & 20.5432 & 0.6910 & 0.2592 & 0.0517 & 0.6144 & 0.1110 & 0.2629 & 70.88 \\
        ViewCrafter & 17.5297 & 0.6054 & 0.3397 & 0.0376 & 0.5534 & 0.1253 & 0.2724 & 15.28 \\
        GEN3C & 14.6572 & 0.4533 & 0.4868 & 0.1012 & 0.5795 & 0.1164 & 0.2625 & 105.90 \\
        \midrule
        
        E3G-5steps & \textbf{22.8885} & 0.7651 & 0.1531 & 0.0148 & 0.7927 & \textbf{0.0936} & 0.2379 & \textbf{1.50} \\
        E3G-full & 22.7650 & \textbf{0.7847} & \textbf{0.1458} & \textbf{0.0126} & \textbf{0.7980} & 0.1010 & \textbf{0.2351} & 5.73 \\
        \bottomrule
    \end{tabular*}
\end{table*}

We assess trajectory accuracy using absolute trajectory error (ATE) and relative pose accuracy using AUC@\(1^\circ\).
SfM scale is calibrated from source depth, and trajectories are aligned by SE(3).
Panoramic methods use full ERP images for reconstruction; ViewCrafter and GEN3C use all eight perspective directions at the source and five target positions, reconstructed jointly as calibrated virtual camera rigs.
We additionally measure spherical reprojection error under ground-truth poses to assess geometric correspondence across views.

We evaluate target-view fidelity using PSNR, SSIM~\cite{wang2004ssim}, and LPIPS~\cite{zhang2018lpips}, and cross-view consistency using MEt3R~\cite{asim2025met3r}.
PSNR and SSIM are evaluated against ground truth on full panoramas for panoramic methods and on perspective views for ViewCrafter and GEN3C.
LPIPS in Tables~\ref{tab:main_comparison} and~\ref{tab:projection_ablation} is computed on eight shared \(512\times256\) perspective viewports at zero pitch, spaced by \(45^\circ\) in yaw with a \(90^\circ\) horizontal field of view.
MEt3R compares generated target views within the same viewports.
Scores are averaged first within each trajectory and then equally across trajectories.
Generation time is measured on a single NVIDIA A800 GPU and reported in minutes per five-target group.

\begin{table*}[!t]
    \centering
    \caption{Ablation study.}
    \label{tab:projection_ablation}
    \small
    \setlength{\tabcolsep}{3pt}
    \begin{tabular*}{\textwidth}{@{\extracolsep{\fill}}lcccccccc@{}}
        \toprule
        Method & PSNR\,\(\uparrow\) & SSIM\,\(\uparrow\) & LPIPS\,\(\downarrow\) & ATE (m)\,\(\downarrow\) & AUC@\(1^\circ\)\,\(\uparrow\) & Reproj. (\(^\circ\))\,\(\downarrow\) & MEt3R\,\(\downarrow\) & Time (min)\,\(\downarrow\) \\
        \midrule
        w/o joint denoising & 21.7381 & 0.7660 & 0.1604 & 0.0205 & 0.6233 & 0.1685 & 0.2805 & 4.43 \\
        w/ point-cloud rendering & 21.5882 & 0.7491 & 0.1554 & 0.0153 & 0.7013 & 0.1068 & 0.2417 & 5.71 \\
        w/ ERP \(2048\times1024\) & 22.4280 & 0.7647 & 0.1514 & 0.0155 & 0.7728 & 0.1035 & 0.2356 & 12.96 \\
        w/ CEA \(2560\times800\) & 22.8825 & 0.7864 & 0.1453 & 0.0101 & 0.8127 & 0.0905 & 0.2395 & 12.35 \\
        \midrule
        w/ CEA \(2048\times640\) (E3G-full) & 22.7650 & 0.7847 & 0.1458 & 0.0126 & 0.7980 & 0.1010 & 0.2351 & 5.73 \\
        \bottomrule
    \end{tabular*}
\end{table*}

\subsection{Results and Comparison}
\label{subsec:results}

\noindent\textbf{Qualitative Results.}
Figure~\ref{fig:qualitative_comparison} compares appearance and structural consistency across views.
PanoWorld and OmniRoam exhibit object deformation and layout distortion.
Matrix-3D preserves overall layout but blurs local textures and contours.
E3G retains sharper textures and boundaries in both scenes while maintaining structure across viewpoints.

SfM reconstruction exposes the corresponding geometric differences.
PanoWorld and OmniRoam produce deformed, scattered structures.
Matrix-3D recovers the apartment layout, but local contours and boundaries between adjacent regions remain diffuse.
E3G produces better-defined structural edges and texture boundaries, more closely matching the reconstruction from ground-truth images.

\par\smallskip
\Needspace{3\baselineskip}
\noindent\textbf{Visual Fidelity and Geometric Consistency.}
E3G produces panoramas of higher visual quality than all baselines,
with better PSNR, SSIM, and LPIPS (Table~\ref{tab:main_comparison}).
These gains are reflected in the sharper textures and better-defined boundaries
in Figure~\ref{fig:qualitative_comparison}.

The generated panoramas also maintain stronger cross-view consistency, including compared with baselines that use rendered geometric guidance.
The SfM results in Figure~\ref{fig:qualitative_comparison}, together with higher pose AUC and lower ATE in Table~\ref{tab:main_comparison}, show that these views support more faithful scene reconstruction and more accurate camera recovery.
Lower reprojection error indicates that cross-view correspondences better agree with the ground-truth camera geometry, while lower MEt3R shows that features remain more consistent after geometric alignment.
E3G therefore preserves image detail together with accurate spatial relationships across viewpoints.

\par\smallskip\noindent\textbf{Generation Efficiency.}
E3G generates the requested panoramas faster than all compared video baselines (Table~\ref{tab:main_comparison}).
Direct target-view generation avoids intermediate video frames, and CEA reduces tokens per denoising step by reallocating samples away from the poles.
Few-step distillation further reduces generation time from 5.73 to 1.50 minutes while retaining quality close to the original model.
The five-step model retains cross-view consistency close to E3G-full, as reflected in its geometric metrics in Table~\ref{tab:main_comparison}.

\subsection{Ablation Studies}
\label{subsec:ablations}

\begin{figure}[!b]
    \centering
    \includegraphics[width=0.94\linewidth]{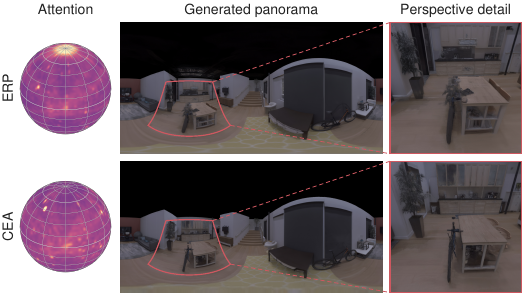}
    \caption{ERP and CEA attention distributions (left), generated panoramas (middle), and matched perspective crops (right).}
    \label{fig:projection_attention}
\end{figure}

\begin{figure}[!tb]
    \centering
    \includegraphics[width=\linewidth]{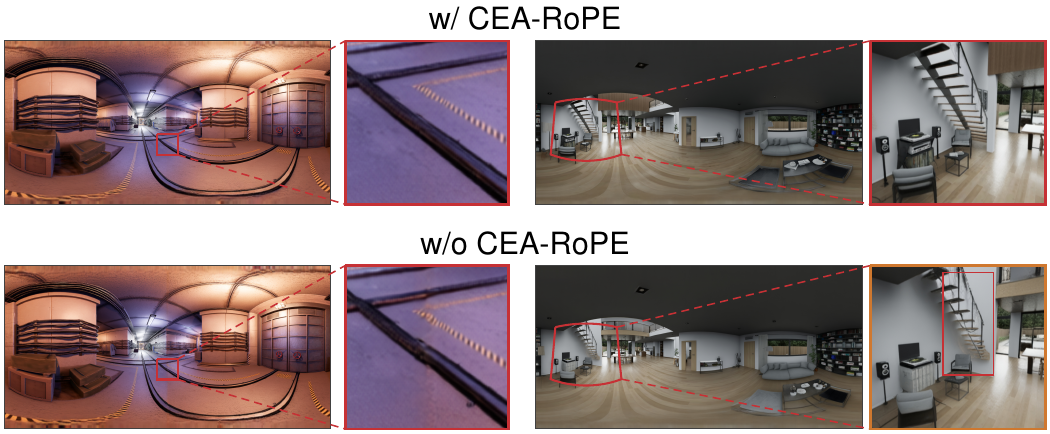}
    \caption{CEA-RoPE (top) versus original RoPE (bottom): seam continuity (left) and local structural detail (right). Insets show matched perspective crops.}
    \label{fig:cea_rope_qualitative}
\end{figure}

\begin{table}[!tb]
    \centering
    \caption{Cross-seam color difference on CEA outputs and ERP exports. Lower is better.}
    \label{tab:cea_rope_color}
    \small
    \setlength{\tabcolsep}{5pt}
    \begin{tabular*}{\columnwidth}{@{\extracolsep{\fill}}lcc@{}}
        \toprule
        Encoding & CEA CDCS\,\(\downarrow\) & ERP CDCS\,\(\downarrow\) \\
        \midrule
        Original RoPE & 6.5712 & 5.4407 \\
        CEA-RoPE & \textbf{5.7773} & \textbf{4.6401} \\
        \bottomrule
    \end{tabular*}
\end{table}

\begin{table*}[!t]
    \centering
    \caption{Adaptation of our framework to different base models. LPIPS is computed on full panoramas.}
    \label{tab:base_model}
    \small
    \setlength{\tabcolsep}{3pt}
    \begin{tabular*}{\textwidth}{@{\extracolsep{\fill}}lcccccccc@{}}
        \toprule
        Model & PSNR\(\uparrow\) & SSIM\(\uparrow\) & LPIPS\(\downarrow\) & ATE (m)\(\downarrow\) & AUC@\(1^\circ\)\(\uparrow\) & Reproj. (\(^\circ\))\(\downarrow\) & MEt3R\(\downarrow\) & Time (min)\(\downarrow\) \\
        \midrule
        FLUX3 & 21.4557 & 0.7704 & 0.1917 & 0.0246 & 0.7202 & 0.1097 & 0.2556 & 2.98 \\
        FLUX.2 [dev] & 21.9156 & 0.7537 & 0.2404 & 0.0298 & 0.7602 & 0.1095 & 0.2562 & 12.63 \\
        Qwen2.1 & 21.5381 & 0.7695 & 0.1984 & 0.0391 & 0.7503 & 0.1104 & 0.2800 & 3.24 \\
        \bottomrule
    \end{tabular*}
\end{table*}

\begin{figure}[!b]
    \centering
    \includegraphics[width=\linewidth]{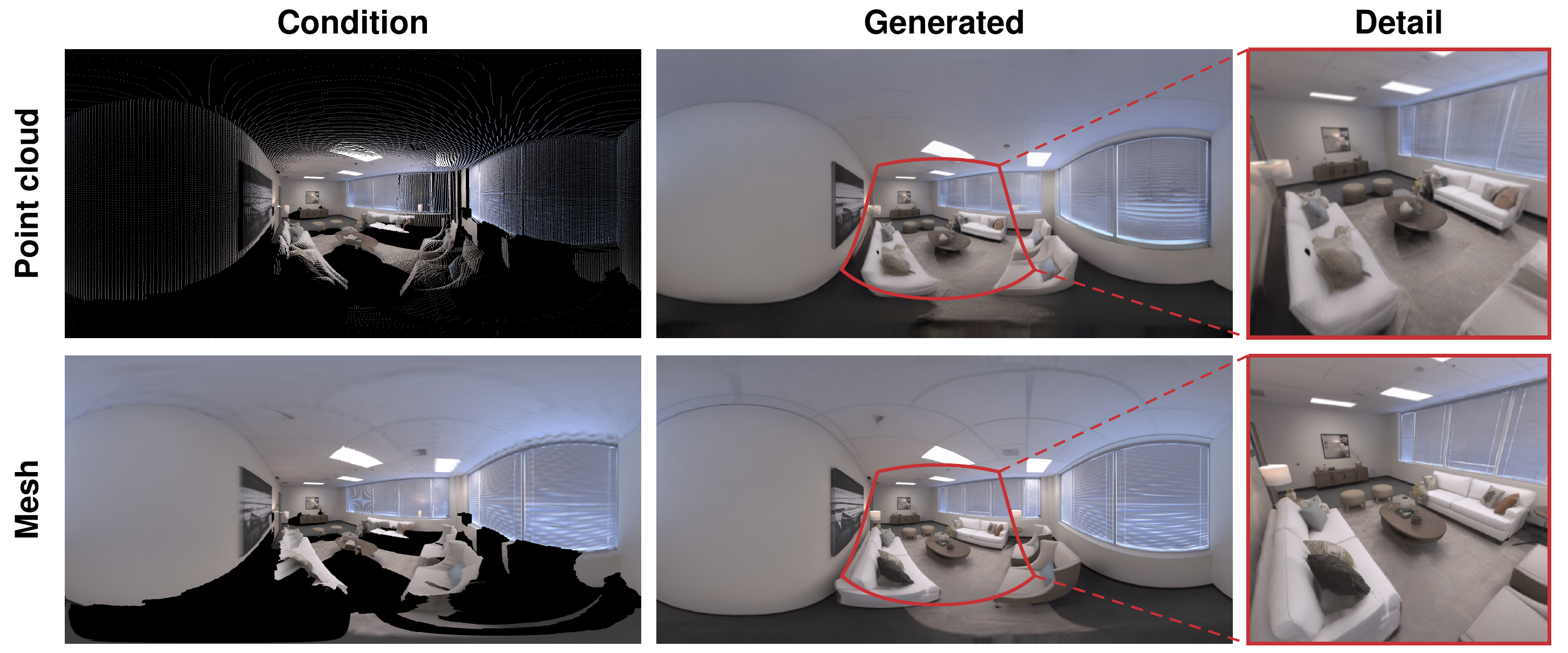}
    \caption{Point-cloud (top) and mesh (bottom) conditioning. Columns show the rendered condition, generated panorama, and matched perspective detail.}
    \label{fig:geometry_conditioning}
\end{figure}

\begin{figure*}[!t]
    \centering
    \captionsetup{skip=6pt}
    \includegraphics[width=0.96\textwidth]{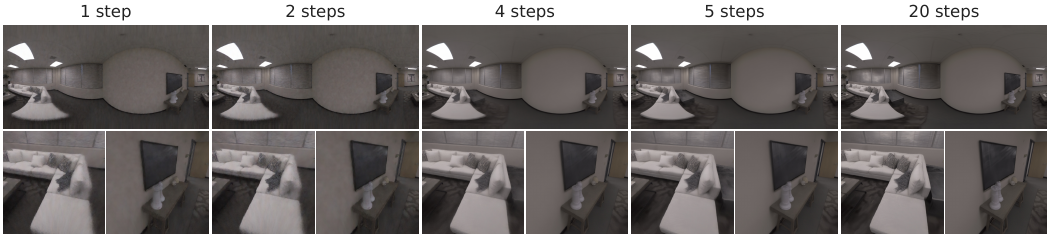}
    \caption{Qualitative comparison of denoising steps. Each column shows a generated panorama above two matched perspective views. The 20-step column shows E3G without distillation.}
    \label{fig:opd_steps}
\end{figure*}

\begin{figure}[!b]
    \centering
    \captionsetup{skip=6pt}
    \includegraphics[width=\linewidth]{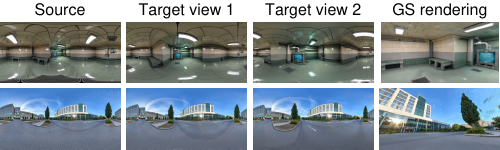}
    \caption{Generalization to a stylized scene (top) and a real outdoor scene (bottom). Each row shows the source panorama, two of the five generated target views, and a rendering of the Gaussian reconstruction.}
    \label{fig:generalization}
\end{figure}

\noindent\textbf{CEA vs. ERP.}
With both representations evaluated at the same resolution, Table~\ref{tab:projection_ablation} shows that, at comparable pixel budgets, CEA \(2560\times800\) achieves higher image fidelity and geometric accuracy than ERP \(2048\times1024\).
Even when ERP panoramas are downsampled at the same width, CEA \(2048\times640\) (E3G-full) improves image quality and cross-view consistency.
This improvement with fewer pixels indicates that allocating samples by spherical area helps the model capture spatial relationships during generation.

We further visualize the distribution of attention over the sphere for both representations.
Figure~\ref{fig:projection_attention} shows that ERP concentrates attention near the poles, whereas CEA distributes it more evenly across the sphere.
The qualitative results show pronounced object deformation with ERP, particularly in the highlighted bicycle, whereas CEA preserves a more coherent shape and finer structure.
Higher-resolution CEA further improves fidelity and geometric accuracy but increases runtime.
We therefore use CEA \(2048\times640\) to balance quality and efficiency: it improves image quality over same-width ERP while substantially reducing generation time.

\par\smallskip\noindent\textbf{Effectiveness of CEA-RoPE.}
CEA-RoPE encodes longitude periodicity and latitude-dependent horizontal scale, providing spherical position relationships for both boundary continuity and local structure.
We compare models trained with original RoPE and CEA-RoPE under identical inference settings, including circular padding before VAE decoding~\cite{wang2023panodiff}.
Figure~\ref{fig:cea_rope_qualitative} shows smoother shading across the bunker seam and more regular staircase treads away from it.
CEA-RoPE also lowers seam-adapted CDCS~\cite{zhang2025parallax} on native CEA outputs and their ERP exports (Table~\ref{tab:cea_rope_color}), improving seam continuity beyond the decoding treatment shared by both models.

\par\smallskip\noindent\textbf{Joint denoising.}
The single-target variant generates each target independently, without direct information exchange across views.
Its geometric consistency deteriorates substantially compared with the full model (Table~\ref{tab:projection_ablation}).
Joint denoising allows predictions at different viewpoints to inform one another throughout completion, helping maintain consistent scene structure in regions not fully specified by the source observation and geometric renderings.

\par\smallskip\noindent\textbf{Geometric Conditioning.}
Mesh conditioning outperforms point-cloud conditioning in image fidelity, pose accuracy, and cross-view consistency (Table~\ref{tab:projection_ablation}).
By connecting neighboring samples into surfaces, the mesh reduces projection holes in observed regions and provides more continuous appearance and spatial references.
In Figure~\ref{fig:geometry_conditioning}, this improvement is reflected in clearer object boundaries and finer local detail.

\par\smallskip
\Needspace{4\baselineskip}
\noindent\textbf{Few-step distillation.}
Figure~\ref{fig:opd_steps} compares the appearance preserved by models distilled for different step counts.
One- and two-step outputs lose local texture and boundary definition.
Four steps recover more detail, but some regions remain blurred; the five-step output preserves sharper boundaries and appearance details closer to 20-step E3G.
We therefore use five-step distillation to shorten sampling while preserving fine scene detail.

\par\smallskip\noindent\textbf{Adaptability Across Base Models.}
We apply our framework to FLUX 3 Image Klein Base~\cite{bfl2026flux3image}, FLUX.2 [dev]~\cite{bflflux2dev}, and Qwen-Image-2.1~\cite{qwenimage21} to examine its applicability across base models.
After approximately 1,000 training steps, all three models generate cross-view-consistent panoramas (Table~\ref{tab:base_model}).
These results demonstrate that E3G's generation framework and CEA representation are applicable across different backbones.

\par\smallskip\noindent\textbf{Generalization.}
Trained exclusively on indoor scenes, E3G maintains cross-view consistency in real outdoor environments and stylized scenes.
The generated panoramas preserve source appearance and spatial layout across viewpoints (Figure~\ref{fig:generalization}).
The Gaussian renderings further preserve scene structure and source appearance.
These results indicate that E3G training equips the backbone with transferable spatial reasoning for coordinating content across viewpoints, building on its pretrained generative capabilities.

\FloatBarrier

% !TeX root = ../main.tex
\section{Conclusion}
\label{sec:conclusion}

We presented E3G, a framework for efficient 3D scene generation that uses coarse scene geometry to directly synthesize consistent panoramas at sparse viewpoints.
It jointly denoises these panoramas on an equal-area CEA grid using CEA-RoPE to encode spherical relationships, coordinating completion across views while preserving panoramic continuity and local structure.
This formulation avoids dense video synthesis and reduces polar oversampling, supporting more balanced attention to scene content and higher quality at lower computational cost.
Experiments across diverse indoor and outdoor scenes demonstrate that E3G combines high visual quality and geometric consistency with substantially faster generation.

\clearpage
{
    \footnotesize
    \setlength{\bibsep}{0pt plus 0pt minus 0pt}
    \bibliographystyle{ieeenat_fullname_citation_order}
    \bibliography{main}

@String(AAAI = {AAAI})

@String(ICCV = {ICCV})

@inproceedings{horizon,
author = {Kun Yan and Lei Ji and Chenfei Wu and Jian Liang and Ming Zhou and Nan Duan and Shuai Ma},
title = {{HORIZON}: High-Resolution Semantically Controlled Panorama Synthesis},
booktitle = AAAI,
year = 2024
}

@article{panoworld2026,
author = {Le Jiang and Xiangyu Bai and Bishoy Galoaa and Shayda Moezzi and Caleb James Lee and Tooba Imtiaz and Edmund Yeh and Jennifer Dy and Yanzhi Wang and Sarah Ostadabbas},
title = {{PanoWorld}: Geometry-Consistent Panoramic Video World Modeling},
journal = {arXiv preprint arXiv:2605.15391},
year = 2026
}

@misc{jia2026panoworldgenerativespatialworld,
  title = {{PanoWorld}: A Generative Spatial World Model for Consistent Whole-House Panorama Synthesis},
  author = {Jinrang Jia and Zhenjia Li and Yijiang Hu and Yifeng Shi},
  year = {2026},
  eprint = {2605.17916},
  archivePrefix = {arXiv},
  primaryClass = {cs.CV},
  url = {https://arxiv.org/abs/2605.17916}
}

@article{spherope2026,
author = {Or Hirschorn and Aaron Olender and Eli Alshan and Ianir Ideses and Lior Fritz and Sagie Benaim},
title = {{SpheRoPE}: Zero-Shot Optimization-Free 360 Panorama Generation with Spherical {RoPE}},
journal = {arXiv preprint arXiv:2606.32033},
year = 2026
}

@article{replica19arxiv,
author = {Julian Straub and Thomas Whelan and Lingni Ma and Yufan Chen and Erik Wijmans and Simon Green and Jakob J. Engel and Raul Mur-Artal and Carl Ren and Shobhit Verma and Anton Clarkson and Mingfei Yan and Brian Budge and Yajie Yan and Xiaqing Pan and June Yon and Yuyang Zou and Kimberly Leon and Nigel Carter and Jesus Briales and Tyler Gillingham and Elias Mueggler and Luis Pesqueira and Manolis Savva and Dhruv Batra and Hauke M. Strasdat and Renzo De Nardi and Michael Goesele and Steven Lovegrove and Richard Newcombe},
title = {The {Replica} Dataset: A Digital Replica of Indoor Spaces},
journal = {arXiv preprint arXiv:1906.05797},
year = 2019
}

@inproceedings{zhong2025unrealzoo,
author = {Fangwei Zhong and Kui Wu and Churan Wang and Hao Chen and Hai Ci and Zhoujun Li and Yizhou Wang},
title = {{UnrealZoo}: Enriching Photo-realistic Virtual Worlds for Embodied {AI}},
booktitle = ICCV,
year = 2025
}

@inproceedings{airsim2017fsr,
author = {Shital Shah and Debadeepta Dey and Chris Lovett and Ashish Kapoor},
title = {{AirSim}: High-Fidelity Visual and Physical Simulation for Autonomous Vehicles},
booktitle = {Field and Service Robotics},
year = 2017
}

@inproceedings{asim2025met3r,
  title = {{MEt3R}: Measuring Multi-View Consistency in Generated Images},
  author = {Mohammad Asim and Christopher Wewer and Thomas Wimmer and Bernt Schiele and Jan Eric Lenssen},
  booktitle = {Proceedings of the IEEE/CVF Conference on Computer Vision and Pattern Recognition},
  year = {2025},
  pages = {6034--6044}
}

@article{wang2004ssim,
  title = {Image Quality Assessment: From Error Visibility to Structural Similarity},
  author = {Zhou Wang and Alan C. Bovik and Hamid R. Sheikh and Eero P. Simoncelli},
  journal = {IEEE Transactions on Image Processing},
  volume = {13},
  number = {4},
  pages = {600--612},
  year = {2004}
}

@inproceedings{zhang2018lpips,
  title = {The Unreasonable Effectiveness of Deep Features as a Perceptual Metric},
  author = {Richard Zhang and Phillip Isola and Alexei A. Efros and Eli Shechtman and Oliver Wang},
  booktitle = {Proceedings of the IEEE Conference on Computer Vision and Pattern Recognition},
  pages = {586--595},
  year = {2018}
}

@inproceedings{he2024cameractrl,
  title = {{CameraCtrl}: Enabling Camera Control for Video Diffusion Models},
  author = {He, Hao and Xu, Yinghao and Guo, Yuwei and Wetzstein, Gordon and Dai, Bo and Li, Hongsheng and Yang, Ceyuan},
  booktitle = {The Thirteenth International Conference on Learning Representations},
  year = {2025},
  url = {https://openreview.net/pdf/681b7a0b97770cc7f4f6d567ad538ce599d0a8a6.pdf}
}

@misc{projcea,
  author = {{PROJ contributors}},
  title = {Cylindrical Equal Area},
  howpublished = {{PROJ} documentation},
  url = {https://proj.org/en/stable/operations/projections/cea.html},
  note = {Accessed November 8, 2026}
}

@inproceedings{miao2026towards,
  title = {Towards Physically Executable {3D} Gaussian for Embodied Navigation},
  author = {Miao, Bingchen and Wei, Rong and Ge, Zhiqi and Sun, Xiaoquan and Gao, Shiqi and Zhu, Jingzhe and Wang, Renhan and Tang, Siliang and Xiao, Jun and Tang, Rui and Li, Juncheng},
  booktitle = {The Fourteenth International Conference on Learning Representations},
  year = {2026},
  url = {https://openreview.net/forum?id=HB6KvsqcAn}
}

@misc{InteriorGS2025,
  title = {{InteriorGS}: A {3D} Gaussian Splatting Dataset of Semantically Labeled Indoor Scenes},
  author = {{SpatialVerse Research Team, Manycore Tech Inc.}},
  year = {2025},
  howpublished = {Dataset},
  url = {https://huggingface.co/datasets/spatialverse/InteriorGS}
}

@article{yu2024viewcrafter,
  author = {Wangbo Yu and Jinbo Xing and Li Yuan and Wenbo Hu and Xiaoyu Li and Zhipeng Huang and Xiangjun Gao and Tien-Tsin Wong and Ying Shan and Yonghong Tian},
  title = {{ViewCrafter}: Taming Video Diffusion Models for High-Fidelity Novel View Synthesis},
  journal = {arXiv preprint arXiv:2409.02048},
  year = {2024}
}

@inproceedings{ren2025gen3c,
  author = {Xuanchi Ren and Tianchang Shen and Jiahui Huang and Huan Ling and Yifan Lu and Merlin Nimier-David and Thomas M{\"u}ller and Alexander Keller and Sanja Fidler and Jun Gao},
  title = {{GEN3C}: {3D}-Informed World-Consistent Video Generation with Precise Camera Control},
  booktitle = {Proceedings of the IEEE/CVF Conference on Computer Vision and Pattern Recognition},
  year = {2025}
}

@article{yang2025matrix3d,
  author = {Zhongqi Yang and Wenhang Ge and Yuqi Li and Jiaqi Chen and Haoyuan Li and Mengyin An and Fei Kang and Hua Xue and Baixin Xu and Yuyang Yin and Eric Li and Yang Liu and Yikai Wang and Hao-Xiang Guo and Yahui Zhou},
  title = {{Matrix-3D}: Omnidirectional Explorable {3D} World Generation},
  journal = {arXiv preprint arXiv:2508.08086},
  year = {2025}
}

@article{liu2026omniroam,
  author = {Yuheng Liu and Xin Lin and Xinke Li and Baihan Yang and Chen Wang and Kalyan Sunkavalli and Yannick Hold-Geoffroy and Hao Tan and Kai Zhang and Xiaohui Xie and Zifan Shi and Yiwei Hu},
  title = {{OmniRoam}: World Wandering via Long-Horizon Panoramic Video Generation},
  journal = {arXiv preprint arXiv:2603.30045},
  year = {2026}
}

@article{li2026panoworld_insta360,
  author = {Haoyuan Li and Dizhe Zhang and Yuemei Zhou and Xiangkai Zhang and Haoran Feng and Xiaofan Lin and Wenjie Jiang and Bo Du and Ming-Hsuan Yang and Lu Qi},
  title = {{PanoWorld}: Real-World Panoramic Generation},
  journal = {arXiv preprint arXiv:2607.09661},
  year = {2026}
}

@article{chen2026pantheon360,
  author = {Ting-Hsuan Chen and Ying-Huan Chen and Tao Tu and Jie-Ying Lee and Cho-Ying Wu and Fangzhou Lin and Hengyuan Zhang and David Paz and Xinyu Huang and Yuliang Guo and Yu-Lun Liu and Yue Wang and Liu Ren},
  title = {{Pantheon360}: Taming Digital Twin Generation via {3D}-Aware 360-Degree Video Diffusion},
  journal = {arXiv preprint arXiv:2605.25449},
  year = {2026}
}

@article{yin2025panoworldx,
  author = {Yuyang Yin and HaoXiang Guo and Fangfu Liu and Mengyu Wang and Hanwen Liang and Eric Li and Yikai Wang and Xiaojie Jin and Yao Zhao and Yunchao Wei},
  title = {{PanoWorld-X}: Generating Explorable Panoramic Worlds via Sphere-Aware Video Diffusion},
  journal = {arXiv preprint arXiv:2509.24997},
  year = {2025}
}

@article{liu2023zero123,
  author = {Ruoshi Liu and Rundi Wu and Basile Van Hoorick and Pavel Tokmakov and Sergey Zakharov and Carl Vondrick},
  title = {{Zero-1-to-3}: Zero-shot One Image to {3D} Object},
  journal = {arXiv preprint arXiv:2303.11328},
  year = {2023},
  url = {https://arxiv.org/abs/2303.11328}
}

@article{sargent2023zeronvs,
  author = {Kyle Sargent and Zizhang Li and Tanmay Shah and Charles Herrmann and Hong-Xing Yu and Yunzhi Zhang and Eric Ryan Chan and Dmitry Lagun and Li Fei-Fei and Deqing Sun and Jiajun Wu},
  title = {{ZeroNVS}: Zero-Shot 360-Degree View Synthesis from a Single Image},
  journal = {arXiv preprint arXiv:2310.17994},
  year = {2023},
  url = {https://arxiv.org/abs/2310.17994}
}

@article{gao2024cat3d,
  author = {Ruiqi Gao and Aleksander Ho{\l}y{\'n}ski and Philipp Henzler and Arthur Brussee and Ricardo Martin-Brualla and Pratul Srinivasan and Jonathan T. Barron and Ben Poole},
  title = {{CAT3D}: Create Anything in {3D} with Multi-View Diffusion Models},
  journal = {arXiv preprint arXiv:2405.10314},
  year = {2024},
  url = {https://arxiv.org/abs/2405.10314}
}

@article{muller2024multidiff,
  author = {Norman M{\"u}ller and Katja Schwarz and Barbara Roessle and Lorenzo Porzi and Samuel Rota Bul{\`o} and Matthias Nie{\ss}ner and Peter Kontschieder},
  title = {{MultiDiff}: Consistent Novel View Synthesis from a Single Image},
  journal = {arXiv preprint arXiv:2406.18524},
  year = {2024},
  url = {https://arxiv.org/abs/2406.18524}
}

@article{wang2023motionctrl,
  author = {Zhouxia Wang and Ziyang Yuan and Xintao Wang and Yaowei Li and Tianshui Chen and Menghan Xia and Ping Luo and Ying Shan},
  title = {{MotionCtrl}: A Unified and Flexible Motion Controller for Video Generation},
  journal = {arXiv preprint arXiv:2312.03641},
  year = {2023},
  url = {https://arxiv.org/abs/2312.03641}
}

@article{xu2024camco,
  author = {Dejia Xu and Weili Nie and Chao Liu and Sifei Liu and Jan Kautz and Zhangyang Wang and Arash Vahdat},
  title = {{CamCo}: Camera-Controllable {3D}-Consistent Image-to-Video Generation},
  journal = {arXiv preprint arXiv:2406.02509},
  year = {2024},
  url = {https://arxiv.org/abs/2406.02509}
}

@article{tang2023mvdiffusion,
  author = {Shitao Tang and Fuyang Zhang and Jiacheng Chen and Peng Wang and Yasutaka Furukawa},
  title = {{MVDiffusion}: Enabling Holistic Multi-view Image Generation with Correspondence-Aware Diffusion},
  journal = {arXiv preprint arXiv:2307.01097},
  year = {2023},
  url = {https://arxiv.org/abs/2307.01097}
}

@article{wang2024dvd360,
  author = {Qian Wang and Weiqi Li and Chong Mou and Xinhua Cheng and Jian Zhang},
  title = {{360DVD}: Controllable Panorama Video Generation with 360-Degree Video Diffusion Model},
  journal = {arXiv preprint arXiv:2401.06578},
  year = {2024},
  url = {https://arxiv.org/abs/2401.06578}
}

@article{xia2025panowan,
  author = {Yifei Xia and Shuchen Weng and Siqi Yang and Jingqi Liu and Chengxuan Zhu and Minggui Teng and Zijian Jia and Han Jiang and Boxin Shi},
  title = {{PanoWan}: Lifting Diffusion Video Generation Models to 360 Degrees with Latitude/Longitude-aware Mechanisms},
  journal = {arXiv preprint arXiv:2505.22016},
  year = {2025},
  url = {https://arxiv.org/abs/2505.22016}
}

@article{lu2024genex,
  author = {Taiming Lu and Tianmin Shu and Junfei Xiao and Luoxin Ye and Jiahao Wang and Cheng Peng and Chen Wei and Daniel Khashabi and Rama Chellappa and Alan L. Yuille and Jieneng Chen},
  title = {{GenEx}: Generating an Explorable World},
  journal = {arXiv preprint arXiv:2412.09624},
  year = {2024},
  url = {https://arxiv.org/abs/2412.09624}
}

@article{chen2022text2light,
  author = {Zhaoxi Chen and Guangcong Wang and Ziwei Liu},
  title = {{Text2Light}: Zero-Shot Text-Driven {HDR} Panorama Generation},
  journal = {arXiv preprint arXiv:2209.09898},
  year = {2022},
  url = {https://arxiv.org/abs/2209.09898}
}

@article{wang2023panodiff,
  author = {Jionghao Wang and Ziyu Chen and Jun Ling and Rong Xie and Li Song},
  title = {360-Degree Panorama Generation from Few Unregistered {NFoV} Images},
  journal = {arXiv preprint arXiv:2308.14686},
  year = {2023},
  url = {https://arxiv.org/abs/2308.14686}
}

@article{kalischek2025cubediff,
  author = {Nikolai Kalischek and Michael Oechsle and Fabian Manhardt and Philipp Henzler and Konrad Schindler and Federico Tombari},
  title = {{CubeDiff}: Repurposing Diffusion-Based Image Models for Panorama Generation},
  journal = {arXiv preprint arXiv:2501.17162},
  year = {2025},
  url = {https://arxiv.org/abs/2501.17162}
}

@misc{bfl2026flux3image,
  author = {{Black Forest Labs}},
  title = {{FLUX} 3 Image Klein},
  year = {2026},
  url = {https://bfl.ai/blog/flux-3-image-klein}
}

@misc{bflflux2dev,
  author = {{Black Forest Labs}},
  title = {{FLUX.2 [dev]}},
  howpublished = {Official model card},
  url = {https://huggingface.co/black-forest-labs/FLUX.2-dev}
}

@misc{qwenimage21,
  author = {{Qwen Team}},
  title = {{Qwen-Image-2.1}},
  howpublished = {Official model card},
  url = {https://huggingface.co/Qwen/Qwen-Image-2.1}
}

@article{zhang2025parallax,
  author = {Yanzheng Zhang and Kun Gao and Zhijia Yang and Chenrui Li and Mingfeng Cai and Yuexin Tian and Haobo Cheng and Zhenyu Zhu},
  title = {Parallax-Tolerant Weakly-Supervised Pixel-Wise Deep Color Correction for Image Stitching of Pinhole Camera Arrays},
  journal = {Sensors},
  volume = {25},
  number = {3},
  pages = {732},
  year = {2025},
  doi = {10.3390/s25030732}
}

@article{li2026diffusionopd,
  author = {Quanhao Li and Junqiu Yu and Kaixun Jiang and Yujie Wei and Zhen Xing and Pandeng Li and Ruihang Chu and Shiwei Zhang and Yu Liu and Zuxuan Wu},
  title = {{DiffusionOPD}: A Unified Perspective of On-Policy Distillation in Diffusion Models},
  journal = {arXiv preprint arXiv:2605.15055},
  year = {2026}
}

@article{zhou2026danceopd,
  author = {Wei Zhou and Xiongwei Zhu and Zelin Xu and Bo Dong and Lixue Gong and Yongyuan Liang and Meng Chu and Leigang Qu and Lingdong Kong and Wei Liu and Tat-Seng Chua},
  title = {{DanceOPD}: On-Policy Generative Field Distillation},
  journal = {arXiv preprint arXiv:2606.27377},
  year = {2026}
}

@article{wimbauer2026stepper,
  author = {Felix Wimbauer and Fabian Manhardt and Michael Oechsle and Nikolai Kalischek and Christian Rupprecht and Daniel Cremers and Federico Tombari},
  title = {{Stepper}: Stepwise Immersive Scene Generation with Multiview Panoramas},
  journal = {arXiv preprint arXiv:2603.28980},
  year = {2026},
  url = {https://arxiv.org/abs/2603.28980}
}

@inproceedings{hollein2023text2room,
  author = {H{\"o}llein, Lukas and Cao, Ang and Owens, Andrew and Johnson, Justin and Nie{\ss}ner, Matthias},
  title = {{Text2Room}: Extracting Textured {3D} Meshes from {2D} Text-to-Image Models},
  booktitle = {Proceedings of the IEEE/CVF International Conference on Computer Vision},
  year = {2023},
  pages = {7909--7920}
}

@article{chung2023luciddreamer,
  author = {Chung, Jaeyoung and Lee, Suyoung and Nam, Hyeongjin and Lee, Jaerin and Lee, Kyoung Mu},
  title = {{LucidDreamer}: Domain-free Generation of {3D} Gaussian Splatting Scenes},
  journal = {arXiv preprint arXiv:2311.13384},
  year = {2023}
}
}

\end{document}